\pdfoutput=1
\documentclass[letterpaper]{article} 
\usepackage[preprint]{aaai2027}  
\usepackage[hyphens]{url}  
\usepackage{graphicx} 
\usepackage{natbib}  
\usepackage{caption} 
\usepackage{amsmath}
\usepackage{amssymb}
\usepackage{multirow}
\usepackage{booktabs}
\title{TCGSB: Tooth Contour-Guided Schr\"odinger Bridge for Anatomy-Preserving Motion Artifact Correction in Oral CBCT}
\author{
    Yujie Liu\textsuperscript{\rm 1}\equalcontrib,
    Haijun Yu\textsuperscript{\rm 1}\equalcontrib,
    Kexian Xie\textsuperscript{\rm 2},
    Yikuang Yuluo\textsuperscript{\rm 1},
    Ao Wang\textsuperscript{\rm 1},\\
    Shuangyang Zhong\textsuperscript{\rm 1},
    Zihao Wang\textsuperscript{\rm 3},
    Fenglin Liu\textsuperscript{\rm 3},
    Yixing Huang\textsuperscript{\rm 1}\corresponding
}
\affiliations{
    \textsuperscript{\rm 1}Institute of Medical Technology, Peking University Health Science Center, Beijing 100191, China\\
    \textsuperscript{\rm 2}Department of Stomatology, Peking University Third Hospital, Beijing 100191, China\\
    \textsuperscript{\rm 3}Engineering Research Center of Industrial Computed Tomography Nondestructive Testing, Ministry of Education, Chongqing University, Chongqing 400044, China\\
    huangyx@pku.edu.cn
}

\begin{document}
\maketitle

\begin{abstract}
Patient motion in oral cone-beam computed tomography (CBCT) can distort tooth contours and compromise the accurate visualization of fine, clinically relevant structures, particularly the dental pulp and root canals. Widely used metrics for evaluating motion artifact correction, such as the structural similarity index measure and peak signal-to-noise ratio, emphasize pixel-level fidelity but often fail to reflect the anatomical completeness of these small yet clinically important structures. To address this issue, we propose a tooth contour-guided Schr\"odinger bridge (TCGSB), a two-stage framework that first constructs a structure-guided degraded endpoint before stochastic refinement. Its tooth contour guidance module jointly predicts tooth-region and boundary responses from the motion-corrupted slice and a preliminary restoration, then uses their fused gate to modulate the restoration residual. Image-to-image Schr\"odinger bridge (I$^{2}$SB) subsequently refines this endpoint to suppress remaining artifacts and recover local anatomical details. Compared with I$^{2}$SB, TCGSB increases recall and the Dice similarity coefficient (DSC) for dental pulp segmentation by 25.15 and 16.74 percentage points, respectively, while reducing the 95th percentile Hausdorff distance (HD95) by 1.37 mm.

\end{abstract}

\begin{links}
    \link{Code}{https://github.com/liuyujie0413/TCGSB}
\end{links}

\section{Introduction}

Cone-beam computed tomography (CBCT) is widely used in dental diagnosis and treatment planning because it provides high-resolution three-dimensional (3D) visualization with a lower radiation dose than conventional computed tomography (CT)~\cite{venkatesh2017cone}. However, its relatively long acquisition time makes CBCT particularly susceptible to patient motion. Involuntary head or mandibular motion disrupts geometric consistency across projection views, producing streaks, ghosting, double contours, and loss of sharpness in reconstructed images~\cite{spinneto2016patient,nardi2016motion,moratin2020head}. These artifacts can distort tooth contours and obscure diagnostically important anatomy, particularly the dental pulp and its narrow root-canal branches. Severe degradation may also necessitate repeated scans and expose patients to additional radiation~\cite{kalabalik2024repetition}. These challenges raise a central question: how can motion artifacts be corrected while preserving the anatomical completeness of fine dental structures?

Existing motion artifact correction methods for oral CBCT can be broadly divided into motion-compensation and learning-based approaches. Motion-compensation methods estimate patient motion trajectories and incorporate them into the reconstruction process~\cite{gu2017translational,eldib2018motion,niebler2019projection,sun2021motion,birklein2023motion}. Although these methods exploit acquisition geometry, they commonly require raw projection data, repeated reconstruction, and accurate motion estimates, which can be difficult to obtain under complex or abrupt motion. Learning-based methods instead correct motion-induced degradation directly from reconstructed images or backprojection representations~\cite{jiang2019wasserstein,ko2021rigid,lin2024deep,zeng2025segmented}. These approaches avoid explicit trajectory estimation, but most are expected to simultaneously remove global artifacts and recover fine anatomical details, often ignoring tooth geometry.

With advances in deep learning, end-to-end learning has become a prevailing paradigm for image restoration~\cite{zamir2022restormer,zhang2026clearair}. Although these methods perform strongly on natural-image restoration tasks, their optimization and evaluation remain centered on pixel-level fidelity. Pixel-wise reconstruction objectives encourage agreement with the reference image, while global image-quality metrics such as peak signal-to-noise ratio (PSNR) and structural similarity index measure (SSIM) summarize fidelity across the restored image. In oral CBCT motion artifact correction, the dental pulp occupies only a small fraction of the CBCT volume, so its omission, contraction, or discontinuity may have limited influence on global PSNR and SSIM scores despite the clinical importance of these structural errors. Consequently, we hypothesize that improvements in global image fidelity do not necessarily indicate complete preservation of fine dental anatomy. Similar limitations of pixel-wise evaluation have been reported in CT reconstruction~\cite{lin2025care}, motivating greater attention to accurately recovering fine dental structures while correcting motion artifacts.

Beyond deterministic restoration, diffusion models have been applied to limited-angle CT reconstruction, low-dose denoising, and streak-artifact reduction~\cite{xie2024prior,gao2024corediff,liu2026multilevel}. Diffusion-bridge models formulate restoration as stochastic transport between source and target image distributions~\cite{li2023bbdm,liu2023i2sb}. Image-to-image Schr\"odinger bridge (I$^{2}$SB) starts from the degraded image rather than Gaussian noise, allowing retained anatomical information to guide stochastic refinement. Recent work on CT field-of-view extension demonstrates that I$^{2}$SB supports one-step inference, substantially reducing sampling time relative to conventional diffusion models~\cite{li2026efficient}. However, endpoint-guided refinement depends on the degraded endpoint retaining reliable structural information~\cite{liu2023i2sb}. CBCT motion can violate this assumption by distorting tooth contours and introducing anatomically incorrect tooth structures before refinement. Without explicit tooth-region and boundary guidance, direct refinement from this endpoint may propagate contour errors and fail to recover fine pulp structures reliably.

To improve anatomical reliability, we propose a tooth contour-guided Schr\"odinger bridge (TCGSB) for oral CBCT motion artifact correction. Its first-stage tooth contour guidance module (TCGM) predicts tooth-region and boundary responses from the corrupted slice and its Restormer restoration~\cite{zamir2022restormer} to guide tooth correction. The resulting image provides a structure-guided degraded endpoint for I$^{2}$SB to remove residual artifacts and refine local details. This two-stage framework combines deterministic structural correction with diffusion-bridge refinement.

Our contributions are summarized as follows:
\begin{itemize}
    \item To address the limited sensitivity of pixel-level objectives to clinically important fine structures, we propose TCGSB, a two-stage framework that suppresses motion artifacts while preserving fine dental anatomy.
    \item To reduce anatomical hallucinations from direct refinement of a motion-distorted endpoint, we design TCGM, which imposes tooth-region and boundary guidance to provide I$^{2}$SB with a structurally more reliable endpoint.
    \item Extensive experiments show that TCGSB achieves the best performance among all evaluated methods. The anatomy-centered gains further support our hypothesis that global pixel fidelity alone does not fully capture fine-anatomy preservation. TCGSB also shows stable correction in metal-affected real motion data and extra-dental regions beyond tooth-contour guidance.
\end{itemize}

\begin{figure*}[t]
\centering
\includegraphics[width=0.95\textwidth]{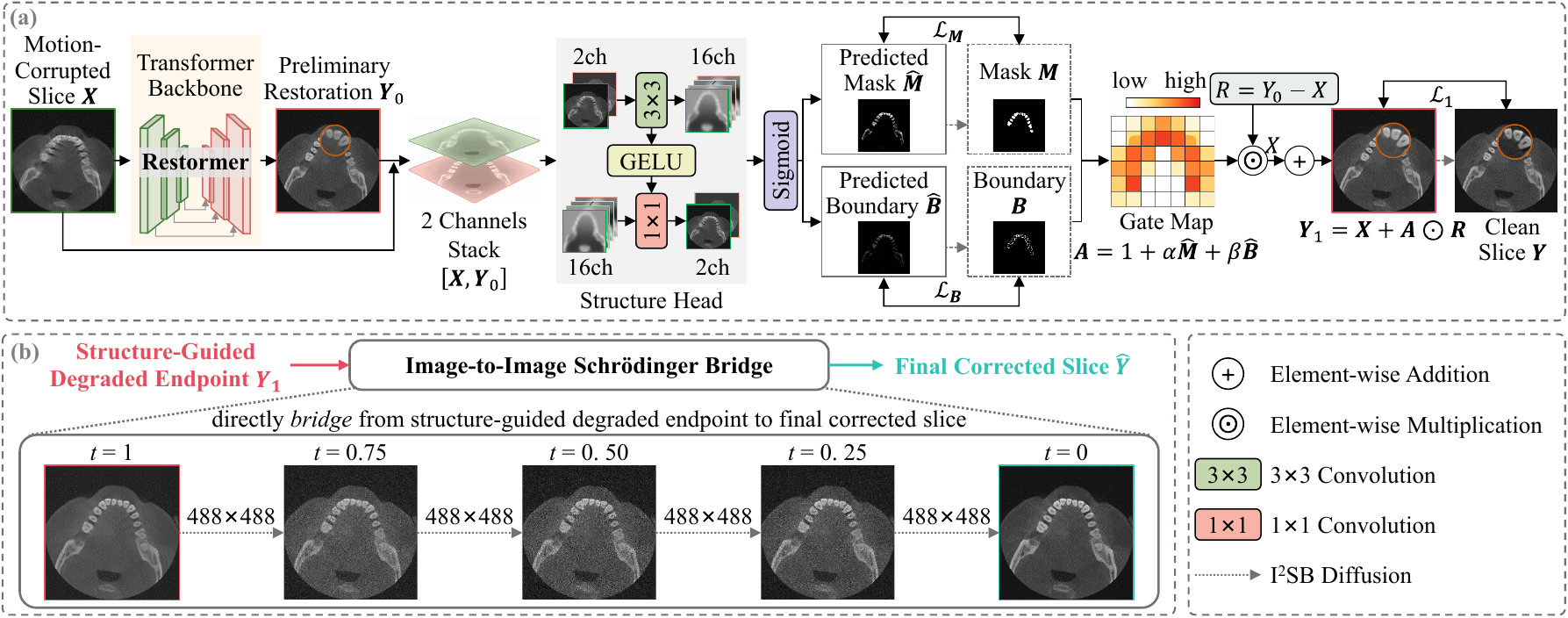}
\caption{Overview of TCGSB. (a) TCGM produces a preliminary restoration $\boldsymbol{Y}_0$ from the motion-corrupted slice $\boldsymbol{X}$. The tooth-region and boundary responses $(\widehat{\boldsymbol{M}},\widehat{\boldsymbol{B}})$ are predicted from $[\boldsymbol{X},\boldsymbol{Y}_0]$, and the resulting gate map $\boldsymbol{A}$ modulates the residual $\boldsymbol{R}=\boldsymbol{Y}_0-\boldsymbol{X}$ to form the structure-guided degraded endpoint $\boldsymbol{Y}_1$ under region, boundary, and reconstruction supervision. (b) $\boldsymbol{Y}_1$ is progressively refined from $t=1$ to $t=0$ by I$^{2}$SB, suppressing residual artifacts and restoring local details to produce the final corrected slice $\widehat{\boldsymbol{Y}}$.}
\label{fig1}
\end{figure*}

\section{Related Work}

\subsubsection{Motion Artifact Correction in Oral CBCT} Motion-compensated CBCT reconstruction models patient motion as scan-specific geometric parameters. Geometry-driven approaches estimate these parameters using opposite projections, Fourier consistency conditions, projection registration, or reprojection~\cite{gu2017translational,berger2017fourier,eldib2018motion,niebler2019projection,sun2021motion}, while later work separately models cranial and mandibular movements~\cite{birklein2023motion}. Learning-assisted variants incorporate learned appearance models, learned similarity functions, differentiable likelihoods, gradient-based optimization, or enhanced landmark detection~\cite{preuhs2020appearance,huang2022reference,thies2024differentiable,thies2025gradient,viriyasaranon2025unsupervised}. A related CT/CBCT line performs learning-based correction on reconstructed images or backprojection representations, using adversarial learning, attention mechanisms, blur-aware correction, or segmented backprojection features to restore motion-degraded images~\cite{jiang2019wasserstein,ko2021rigid,lin2024deep,zeng2025segmented}. TCGSB is an image-domain method but organizes restoration as deterministic endpoint construction followed by stochastic bridge refinement rather than as a single direct mapping.

\subsubsection{Deterministic, Diffusion, and Bridge Restoration} Deterministic restoration networks learn direct degraded-to-clean mappings using residual convolutional networks or transformers~\cite{chen2017redcnn,zamir2022restormer}. Diffusion models parameterize iterative reverse transitions~\cite{ho2020denoising}, while conditional variants adapt this process to image-to-image restoration~\cite{saharia2022palette}. In CT imaging, diffusion priors have further been combined with acquisition physics and contextual error modeling for limited-angle reconstruction and low-dose denoising~\cite{liu2023dolce,gao2024corediff}. Brownian-bridge and Schr\"odinger-bridge models formulate image translation as stochastic transport between paired source and target distributions~\cite{li2023bbdm,liu2023i2sb}. TCGSB adopts I$^{2}$SB transport and introduces task-specific endpoint construction, where tooth-region and boundary responses modulate a deterministic restoration before bridge refinement.

\subsubsection{Anatomy-Aware Restoration and Evaluation} Anatomical priors have been incorporated into CT reconstruction through adaptive regularization, patient-specific frequency or view guidance, and segmentation-aware objectives~\cite{shieh2015improving,xie2024prior,liu2024twoview,liu2026multilevel}. The completeness-aware reconstruction enhancement framework uses predictions from a frozen segmentation model to evaluate anatomical completeness and supervise diffusion-based enhancement for sparse-view CT~\cite{lin2025care}. For oral CBCT, tooth instance and pulp segmentation (TIPs) provides tooth and pulp segmentations for anatomy-aware supervision and evaluation~\cite{zhong2025tips}. TCGSB draws on this anatomy-centered line by using tooth-region and boundary responses to construct a structure-guided degraded endpoint for I$^{2}$SB refinement.

\section{Methodology}

As shown in Figure~\ref{fig1}, TCGSB first uses TCGM to construct a structure-guided degraded endpoint $\boldsymbol{Y}_1$ by modulating a preliminary restoration residual with tooth-region and boundary responses (Figure~\ref{fig1}(a)). I$^{2}$SB then refines $\boldsymbol{Y}_1$ to produce the final corrected slice $\widehat{\boldsymbol{Y}}$ (Figure~\ref{fig1}(b)).

\subsection{Preliminaries}

Oral CBCT acquires two-dimensional projections from multiple angles and reconstructs them into a 3D volume. Ideally, the patient remains stationary during scanning. Let $\mu(\boldsymbol{r})$ denote the 3D linear attenuation coefficient distribution of the stationary anatomy, and $\beta_i$ denote the $i$-th projection view. The ideal projection can be written as
\begin{equation}
    q_i(\boldsymbol{u})
    =
    \left[
    \mathcal{P}_{\beta_i}
    \mu
    \right](\boldsymbol{u}),
    \label{eq:static_projection}
\end{equation}
where $\boldsymbol{u}$ denotes the detector coordinates and $\mathcal{P}_{\beta_i}$ is the cone-beam projection operator at the corresponding view.

In practice, however, the patient may undergo involuntary motion during scanning, which can be approximated as a projection-view-dependent rigid transformation $\boldsymbol{\gamma}_i$:
\begin{equation}
    q_i^{\mathrm{m}}(\boldsymbol{u})
    =
    \left[
    \mathcal{P}_{\beta_i}
    \left(
    \mathcal{D}_{\boldsymbol{\gamma}_i}
    \mu
    \right)
    \right](\boldsymbol{u})
    +
    \eta_i(\boldsymbol{u}),
    \label{eq:motion_projection}
\end{equation}
where $\mathcal{D}_{\boldsymbol{\gamma}_i}$ denotes the motion operator induced by head pose $\boldsymbol{\gamma}_i$ at view $i$, $q_i^{\mathrm{m}}$ the motion-corrupted projection, and $\eta_i$ noise and other unmodeled errors. View-dependent variation in $\boldsymbol{\gamma}_i$ disrupts geometric consistency among projections. Conventional reconstruction propagates this inconsistency to the image domain, producing streaking, ghosting, blurred tooth boundaries, and localized structural distortions.

Let $\boldsymbol{Y}$ denote a clean slice reconstructed from ideal projections and $\boldsymbol{X}$ the corresponding motion-corrupted slice. The slices are expressed as
\begin{equation}
    \boldsymbol{Y} =
    \mathcal{S}
    \left(
    \operatorname{Rec}
    \left(
    \{q_i\}_{i=1}^{n_{\mathrm{view}}}
    \right)
    \right),
    \quad
    \boldsymbol{X} =
    \mathcal{S}
    \left(
    \operatorname{Rec}
    \left(
    \{q_i^{\mathrm{m}}\}_{i=1}^{n_{\mathrm{view}}}
    \right)
    \right),
    \label{eq:reconstructed_slices}
\end{equation}
where $\operatorname{Rec}(\cdot)$ denotes the CBCT reconstruction operator and $\mathcal{S}(\cdot)$ denotes slice extraction.

Accordingly, we formulate correction as an image-domain mapping from the reconstructed motion-corrupted slice $\boldsymbol{X}$ to the clean target $\boldsymbol{Y}$, without explicitly estimating $\{\boldsymbol{\gamma}_i\}$. Because $\boldsymbol{X}$ may already contain distorted tooth contours, TCGM uses tooth-region and boundary responses to construct a structure-guided degraded endpoint before I$^{2}$SB refinement.

\subsection{Tooth Contour-Guided Degraded Endpoint Construction}
\subsubsection{Preliminary Restoration and Residual Formulation}

To construct the structure-guided degraded endpoint, TCGM first employs a single-channel Restormer $F_{\boldsymbol{\theta}}$~\cite{zamir2022restormer} to obtain a preliminary restoration from the motion-corrupted slice $\boldsymbol{X}$:
\begin{equation}
    \boldsymbol{Y}_{0} = F_{\boldsymbol{\theta}}(\boldsymbol{X}),
    \label{eq:initial_restoration}
\end{equation}
where $\boldsymbol{Y}_0$ denotes the preliminary restoration predicted solely from $\boldsymbol{X}$; the paired clean image $\boldsymbol{Y}$ is used only as supervision during training. We define the restoration residual relative to the input as
\begin{equation}
    \boldsymbol{R} = \boldsymbol{Y}_0 - \boldsymbol{X}.
    \label{eq:3}
\end{equation}

\subsubsection{Structure-Guided Residual Modulation}

We next predict tooth-region and boundary responses to spatially modulate $\boldsymbol{R}$. The input $\boldsymbol{X}$ retains the observed content and motion-artifact distribution, whereas $\boldsymbol{Y}_0$ provides the preliminary restoration. We therefore concatenate $\boldsymbol{X}$ and $\boldsymbol{Y}_0$ along the channel dimension and feed the resulting two-channel tensor into a structure prediction head $H_{\boldsymbol{\psi}}$:
\begin{equation}
    \left[\widehat{\boldsymbol{M}},\widehat{\boldsymbol{B}}\right]
    =
    \sigma\!\left(
        H_{\boldsymbol{\psi}}\!\left([\boldsymbol{X},\boldsymbol{Y}_{0}]\right)
    \right),
    \label{eq:tooth_region_boundary_prediction}
\end{equation}
where $\widehat{\boldsymbol{M}}$ and $\widehat{\boldsymbol{B}}$ denote soft tooth-region and boundary responses, respectively. The structure prediction head consists of a $3 \times 3$ convolution, a Gaussian error linear unit (GELU) activation, and a $1 \times 1$ convolution. A sigmoid function $\sigma(\cdot)$ constrains both responses to $[0,1]$. We then fuse these complementary responses into a gate map:
\begin{equation}
    \boldsymbol{A} = 1 + \alpha\widehat{\boldsymbol{M}} + \beta\widehat{\boldsymbol{B}}.
    \label{eq:structure_modulation_map}
\end{equation}

Because $\widehat{\boldsymbol{M}},\widehat{\boldsymbol{B}}\in[0,1]$, the gate remains close to one where both responses are low, retaining the base Restormer correction, and increases the residual magnitude at locations emphasized by the tooth-region and boundary responses. The output of the first stage is defined as
\begin{equation}
    \boldsymbol{Y}_{1}
    =
    \boldsymbol{X} + \boldsymbol{A} \odot \boldsymbol{R}.
    \label{eq:structure_guided_residual_modulation}
\end{equation}

The resulting $\boldsymbol{Y}_{1}$ serves as the structure-guided degraded endpoint for the subsequent I$^{2}$SB process.

\subsubsection{Structure-Aware Supervision}

To encourage the structure prediction head to learn spatial responses consistent with tooth anatomy, we introduce tooth-region and boundary supervision during training. A frozen TIPs model, trained exclusively on the simulated training patients, is applied to each clean simulated training image to generate the tooth-region pseudo-label $\boldsymbol{M}$; the boundary pseudo-label $\boldsymbol{B}$ is derived from the corresponding TIPs tooth segmentation. No simulated test or clinical image is used to train or fine-tune this TIPs model. We define the two structural losses using binary cross-entropy (BCE) and Dice losses as
\begin{equation}
\begin{aligned}
    \mathcal{L}_{\mathrm{M}} &= \mathcal{L}_{\mathrm{BCE}}\left(\widehat{\boldsymbol{M}},\boldsymbol{M}\right)
    + \mathcal{L}_{\mathrm{Dice}}\left(\widehat{\boldsymbol{M}},\boldsymbol{M}\right),\\
    \mathcal{L}_{\mathrm{B}} &= \mathcal{L}_{\mathrm{BCE}}\left(\widehat{\boldsymbol{B}},\boldsymbol{B}\right)
    + \mathcal{L}_{\mathrm{Dice}}\left(\widehat{\boldsymbol{B}},\boldsymbol{B}\right).
\end{aligned}
\label{eq:structural_losses}
\end{equation}

The complete TCGM objective is
\begin{equation}
    \mathcal{L}_{\mathrm{TCGM}}
    = \left\|\boldsymbol{Y}_{1}-\boldsymbol{Y}\right\|_{1}
    + \mathcal{L}_{\mathrm{seg}},
    \label{eq:structure_aware_loss}
\end{equation}
where $\mathcal{L}_{\mathrm{seg}}=\lambda_{\mathrm{M}}\mathcal{L}_{\mathrm{M}}+\lambda_{\mathrm{B}}\mathcal{L}_{\mathrm{B}}$. The $L_1$ term preserves full-slice fidelity, while $\mathcal{L}_{\mathrm{seg}}$ constrains the tooth-region and boundary responses defining the gate map $\boldsymbol{A}$. Thus, structural supervision guides restoration via residual modulation and endpoint construction, not solely as an auxiliary segmentation objective.

\subsection{Schr\"odinger Bridge Refinement}

TCGM constructs the structure-guided degraded endpoint $\boldsymbol{Y}_1$ with explicit tooth-region and boundary guidance, but $\boldsymbol{Y}_1$ is not the final corrected slice. We therefore employ I$^{2}$SB to learn the remaining transport from $\boldsymbol{Y}_1$ to the clean target $\boldsymbol{Y}$. This second stage suppresses residual artifacts over the full slice and refines local anatomical details that are not fully resolved by deterministic endpoint construction.

Unlike conditional diffusion models initialized from Gaussian noise, I$^{2}$SB constructs a stochastic process between the paired endpoints $(\boldsymbol{Y},\boldsymbol{Y}_1)$. In TCGSB, the source endpoint is $\boldsymbol{Y}_1$ rather than the original motion-corrupted slice $\boldsymbol{X}$, so the bridge begins from an image whose construction explicitly incorporates tooth-region and boundary guidance.

Let $\boldsymbol{Y}$ denote the clean endpoint at $t=0$ and $\boldsymbol{Y}_1$ the structure-guided degraded endpoint at $t=1$. Given a training endpoint pair, the intermediate state $\boldsymbol{U}_t$ at continuous time $t\in[0,1]$ is sampled from the analytical posterior:
\begin{equation}
    \boldsymbol{U}_{t}
    =
    \frac{\bar{v}_{t}}
    {v_{t}+\bar{v}_{t}}\boldsymbol{Y}
    +
    \frac{v_{t}}
    {v_{t}+\bar{v}_{t}}\boldsymbol{Y}_{1}
    +
    \sqrt{
    \frac{v_{t}\bar{v}_{t}}
    {v_{t}+\bar{v}_{t}}
    }\boldsymbol{\xi},
    \quad
    \boldsymbol{\xi} \sim \mathcal{N}_{\mathrm{std}}.
    \label{eq:sb_intermediate_state}
\end{equation}
Here, $v_{t}$ and $\bar{v}_{t}$ denote the diffusion variances accumulated from both endpoints, and $\boldsymbol{\xi}$ is element-wise independent standard Gaussian noise matching the image dimensions. This construction satisfies two boundary conditions: $\boldsymbol{U}_{t}$ reduces to the clean image $\boldsymbol{Y}$ at $t=0$ and to the structure-guided degraded endpoint $\boldsymbol{Y}_{1}$ at $t=1$. Thus, reverse sampling refines $\boldsymbol{Y}_1$ toward $\boldsymbol{Y}$ rather than generating from noise.

A noise prediction network $G_{\boldsymbol{\phi}}$ estimates the normalized restoration direction from an intermediate state toward the clean endpoint $\boldsymbol{Y}$. Its training objective is
\begin{equation}
    \mathcal{L}_{\mathrm{SB}}
    =
    \mathbb{E}_{t,\boldsymbol{\xi}}
    \left[
    \left\|
    G_{\boldsymbol{\phi}}(\boldsymbol{U}_{t},t)
    -
    \frac{\boldsymbol{U}_{t}-\boldsymbol{Y}}{\sqrt{v_{t}}}
    \right\|_{2}^{2}
    \right],
    \label{eq:sb_refinement_loss}
\end{equation}
where $\mathbb{E}_{t,\boldsymbol{\xi}}[\cdot]$ denotes expectation over random timesteps $t$ with $v_t>0$ and standard Gaussian noise $\boldsymbol{\xi}$. This objective trains the bridge network to predict the clean-directed transition from intermediate states. The second stage retains the standard I$^{2}$SB objective; structural guidance enters the bridge through its source endpoint $\boldsymbol{Y}_1$ rather than through an additional segmentation loss. 

\subsection{Training and Inference}

TCGSB adopts a sequential two-stage training strategy. We first train the preliminary restoration network $F_{\boldsymbol{\theta}}$ and the structure prediction head $H_{\boldsymbol{\psi}}$ using paired motion-corrupted slices $\boldsymbol{X}$, clean reference slices $\boldsymbol{Y}$, tooth-region labels $\boldsymbol{M}$, and boundary labels $\boldsymbol{B}$. Together, $F_{\boldsymbol{\theta}}$ and $H_{\boldsymbol{\psi}}$ form TCGM and are optimized using Eq.~\eqref{eq:structure_aware_loss}, so that full-slice reconstruction and structural supervision jointly determine the endpoint $\boldsymbol{Y}_1$.

After first-stage training, we freeze $F_{\boldsymbol{\theta}^{*}}$ and $H_{\boldsymbol{\psi}^{*}}$ and use TCGM to generate the structure-guided degraded endpoint $\boldsymbol{Y}_1$ for each training sample. We then treat $(\boldsymbol{Y},\boldsymbol{Y}_1)$ as the clean and degraded endpoints, respectively, and optimize the bridge network $G_{\boldsymbol{\phi}}$ using Eq.~\eqref{eq:sb_refinement_loss}. The overall optimization is summarized as
\begin{equation}
\begin{aligned}
(\boldsymbol{\theta}^{*},\boldsymbol{\psi}^{*})
&=
\arg\min_{\boldsymbol{\theta},\boldsymbol{\psi}}
\mathcal{L}_{\mathrm{TCGM}},
\boldsymbol{\phi}^{*}=
\arg\min_{\boldsymbol{\phi}}
\mathcal{L}_{\mathrm{SB}}.
\end{aligned}
\label{eq:overall_training}
\end{equation}

At inference, only a motion-corrupted slice $\boldsymbol{X}$ is required. TCGM first constructs the source endpoint $\boldsymbol{Y}_1$, which initializes the reverse bridge process. The trained bridge network then progressively refines $\boldsymbol{Y}_1$ to obtain the final corrected slice $\widehat{\boldsymbol{Y}}$:
\begin{equation}
\boldsymbol{Y}_{1}
=
\operatorname{TCGM}_{\boldsymbol{\theta}^{*},\boldsymbol{\psi}^{*}}(\boldsymbol{X}),
\quad
\widehat{\boldsymbol{Y}}
=
\operatorname{Sample}
\left(
\boldsymbol{Y}_{1};G_{\boldsymbol{\phi}^{*}}
\right),
\label{eq:overall_inference}
\end{equation}
where $\operatorname{Sample}(\cdot;G_{\boldsymbol{\phi}^{*}})$ denotes the reverse bridge sampling process implemented by $G_{\boldsymbol{\phi}^{*}}$.

For 3D oral CBCT data, we apply this inference independently to each two-dimensional slice and reassemble the corrected slices in their original spatial order to form a 3D volume.

\section{Experiments}

\begin{figure*}[t]
\centering
\includegraphics[width=0.9\textwidth]{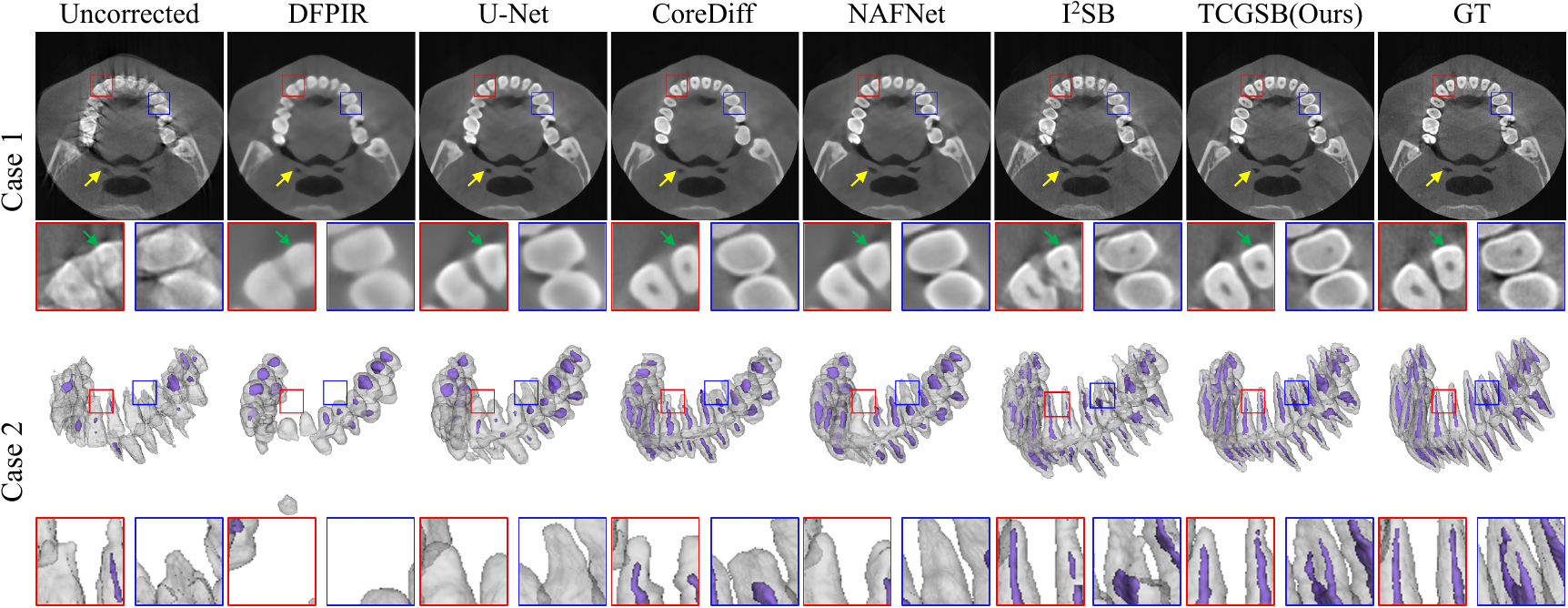} 
\caption{Qualitative comparison on simulated motion data. Gray and purple denote the tooth and pulp segmentations, respectively. The green and yellow arrows indicate a representative tooth and an extra-dental region, respectively.}
\label{fig2}
\end{figure*}

\subsection{Experiment Settings}
\subsubsection{Datasets}

We selected 48 clinical CBCT cases without noticeable motion artifacts and split them by patient into 34, 6, and 8 cases for training, validation, and testing, respectively. Simulated motion data were synthesized by applying view-dependent six-degree-of-freedom rigid motion to the projection geometry, including translations along and rotations about the $x$, $y$, and $z$ axes. The motion trajectories combined smooth variations with occasional abrupt changes, and each reconstructed volume contained 332 axial slices of size $488 \times 488$. After splitting, 83 paired slices were selected from each training and validation case, while all 332 slices from each test case were retained for evaluation.

Sixteen real-motion cases with visible motion artifacts were collected, most of which also exhibited varying degrees of metal artifacts. For quantitative evaluation, the second acquisition of each case was rigidly registered and used as the reference image for metric computation.

\subsubsection{Implementation Details}

TCGSB was implemented in PyTorch and trained sequentially in two stages. All models were trained and applied slice-wise on $488 \times 488$ single-channel CBCT images. In the first stage, the Restormer-based TCGM was trained from scratch using Adam with an initial learning rate of $1\times10^{-4}$ and cosine annealing. We used a batch size of 1 and accumulated gradients over four iterations. After training, TCGM was fixed, and its outputs were used as structure-guided degraded endpoints for the second stage. Loss weights were set to $\lambda_{\mathrm{M}}=0.025$ and $\lambda_{\mathrm{B}}=0.05$. The coefficients of the gate map were set to $\alpha=0.2$ and $\beta=0.5$. The I$^{2}$SB bridge network was optimized from scratch using AdamW with a learning rate of $5\times10^{-5}$ and a batch size of 2. The learning rate was multiplied by 0.99 every 1,000 iterations, with an exponential moving average decay of 0.99. The bridge used 1,000 diffusion timesteps and one sampling step during inference. For each model configuration, all reported evaluations used the same checkpoint and fixed sampling seed for stochastic inference methods. All experiments were performed on a single modified NVIDIA GeForce RTX 4090 GPU with 48 GB.

\subsubsection{Baselines and Evaluation}

We compare TCGSB with five representative restoration baselines: the convolutional encoder-decoder U-Net~\cite{ronneberger2015unet}; two deterministic restorers, NAFNet~\cite{chen2022simple} and DFPIR~\cite{tian2025dfpir}; and diffusion-based CoreDiff~\cite{gao2024corediff} and bridge-based I$^{2}$SB~\cite{liu2023i2sb}. We use publicly released implementations and train and test them on the same datasets. Restormer~\cite{zamir2022restormer}, which serves as the preliminary restoration backbone in TCGM, is additionally evaluated in the ablation study.

Global pixel-level fidelity is evaluated using PSNR and SSIM, while anatomical preservation is assessed using the same fixed TIPs model. The TIPs segmentations of the clean reference or registered volumes serve as pseudo-reference masks. We report mean recall, the Dice similarity coefficient (DSC), and the 95th percentile Hausdorff distance (HD95) for each reassembled 3D test volume. Paired $t$-tests are performed on the eight paired patient-level measurements ($n=8$). PSNR and SSIM are computed per slice and then averaged within each patient. All metrics are finally averaged across the test patients, which serve as the paired units for statistical testing. Since artifact-free clinical ground truth (GT) is unavailable, the rigidly registered second scan is used only as an approximate reference. Accordingly, the clinical measurements are interpreted as exploratory case-level observations rather than independent validation against GT.

\begin{figure}[t]
\centering
\includegraphics[width=0.9\columnwidth]{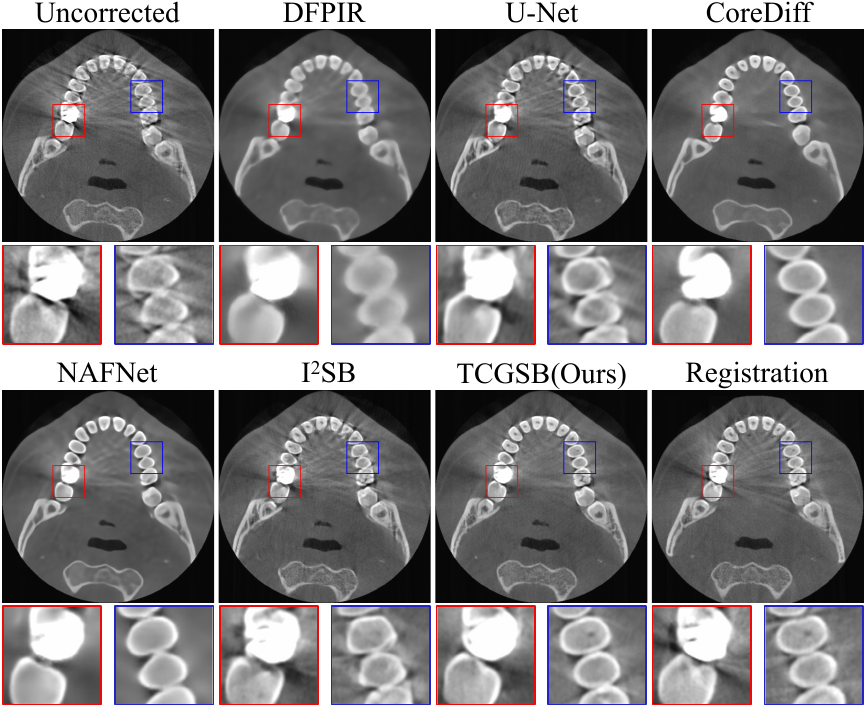}
\caption{Qualitative comparison on real motion data. Registration denotes the reference image after rigid registration.}
\label{fig3}
\end{figure}

\begin{table*}[t]
\centering
\small

\begin{tabular}{@{}lcccccccc@{}}
\toprule
\multirow{2}{*}{Method}
& \multicolumn{3}{c}{Teeth}
& \multicolumn{3}{c}{Pulp}
& \multirow{2}{*}{PSNR$\uparrow$}
& \multirow{2}{*}{SSIM$\uparrow$} \\

\cmidrule(lr){2-4}
\cmidrule(lr){5-7}

& Recall$\uparrow$
& DSC$\uparrow$
& HD95$\downarrow$
& Recall$\uparrow$
& DSC$\uparrow$
& HD95$\downarrow$
& & \\

\midrule

Uncorrected
& 37.66
& 60.63
& 8.73
& 8.55
& 16.30
& 25.58
& 29.90
& 0.7665 \\

DFPIR
& 23.16
& 55.21
& 12.78
& 7.83
& 18.97
& 26.89
& 30.98
& 0.8460 \\

U-Net
& 49.09
& 71.51
& 5.27
& 16.49
& 30.11
& 13.85
& 32.21
& 0.8770 \\

CoreDiff
& 48.49
& 69.10
& 5.20
& 19.62
& 27.13
& 11.00
& 30.58
& 0.8505 \\

NAFNet
& 58.66
& 76.92
& 4.16
& 28.14
& 38.37
& 8.96
& \underline{33.85}
& \underline{0.9029} \\

I$^{2}$SB
& \underline{69.19}
& \underline{80.06}
& \underline{1.53}
& \underline{29.10}
& \underline{40.52}
& \underline{2.69}
& 32.57
& 0.8798 \\

\midrule

TCGSB (Ours)
& \textbf{78.63}\textsuperscript{**}
& \textbf{86.77}\textsuperscript{*}
& \textbf{1.06}\textsuperscript{**}
& \textbf{54.25}\textsuperscript{***}
& \textbf{57.26}\textsuperscript{***}
& \textbf{1.32}\textsuperscript{***}
& \textbf{34.15}
& \textbf{0.9085} \\

\bottomrule
\end{tabular}
\caption{Quantitative comparison on the simulated motion data. Recall is macro-averaged over reference-present instances, whereas DSC and HD95 use merged foreground masks. Recall and DSC are in \%, HD95 in mm, and PSNR in dB. Best values are in bold; second-best are underlined. Superscripts on TCGSB indicate significance in patient-level paired $t$-tests ($n=8$) against the best non-TCGSB method per metric:
\textsuperscript{*}$p<0.05$,
\textsuperscript{**}$p<0.01$, and
\textsuperscript{***}$p<0.001$.
}
\label{tab1}
\end{table*}

\begin{table}[t]
\centering
\small
\setlength{\tabcolsep}{3pt}
\renewcommand{\arraystretch}{1.10}

\begin{tabular}{@{}lccccc@{}}
\toprule
Variant
& Recall$\uparrow$
& DSC$\uparrow$
& HD95$\downarrow$
& PSNR$\uparrow$
& SSIM$\uparrow$ \\
\midrule

Restormer
& 52.56
& 72.19
& 5.13
& 31.09
& 0.8604 \\

TCGM
& 64.29
& 80.37
& 3.99
& 33.78
& 0.9031 \\

TCGSB
& \textbf{78.63}
& \textbf{86.77}
& \textbf{1.06}
& \textbf{34.15}
& \textbf{0.9085} \\

\bottomrule
\end{tabular}

\caption{Component ablation results for tooth segmentation.}
\label{tab2_teeth}
\end{table}

\begin{table}[t]
\centering
\small
\setlength{\tabcolsep}{3pt}
\renewcommand{\arraystretch}{1.10}

\begin{tabular}{@{}lccccc@{}}
\toprule
Variant
& Recall$\uparrow$
& DSC$\uparrow$
& HD95$\downarrow$
& PSNR$\uparrow$
& SSIM$\uparrow$ \\
\midrule

Restormer
& 23.95
& 36.41
& 8.64
& 31.09
& 0.8604 \\

TCGM
& 31.35
& 47.37
& 8.46
& 33.78
& 0.9031 \\

TCGSB
& \textbf{54.25}
& \textbf{57.26}
& \textbf{1.32}
& \textbf{34.15}
& \textbf{0.9085} \\

\bottomrule
\end{tabular}

\caption{Component ablation results for pulp segmentation.}
\label{tab2_pulp}
\end{table}

\begin{table}[t]
\centering

\small
\setlength{\tabcolsep}{3pt}
\renewcommand{\arraystretch}{1.15}

\begin{tabular}{@{}lcccc@{}}
\toprule

Variant
& \shortstack{Time$\downarrow$\\(ms/slice)}
& \shortstack{Time$\downarrow$\\(s/volume)}
& \shortstack{Peak GPU$\downarrow$\\(MiB)}
& \shortstack{Params.$\downarrow$\\(M)} \\

\midrule

TCGM only
& 169.412
& 56.245 $\pm$ 0.152
& 34620.4
& 31.105 \\

I$^{2}$SB only
& \textbf{50.299}
& \textbf{16.699 $\pm$ 0.020}
& \textbf{12844.2}
& \textbf{29.005} \\

TCGSB
& 219.676
& 72.932 $\pm$ 0.141
& 34620.4
& 60.110 \\

\bottomrule
\end{tabular}
\caption{Comparison of the computational efficiency. Time per volume is reported as mean $\pm$ standard deviation.}
\label{tab3}
\end{table}

\subsection{Main Results}
\subsubsection{Performance on Simulated Motion Data}

Table~\ref{tab1} summarizes quantitative results on simulated motion data. TCGSB achieves the best performance across all six TIPs-based metrics for tooth and pulp preservation. Relative to I$^{2}$SB, the strongest pulp-metric baseline, TCGSB improves PSNR and SSIM by 1.58 dB and 0.0287, respectively. However, its margins over NAFNet, the runner-up on these global metrics, do not reach statistical significance ($p_{\mathrm{PSNR}}=0.3153$ and $p_{\mathrm{SSIM}}=0.0998$). In contrast, TCGSB improves pulp recall and DSC over I$^{2}$SB by 25.15 and 16.74 percentage points, respectively, while reducing HD95 by 1.37 mm. This discrepancy suggests that errors in small pulp structures have a limited effect on PSNR and SSIM, which primarily emphasize pixel-level fidelity across the entire image.

Case 1 in Figure~\ref{fig2} compares the correction of motion artifacts. Although the diffusion-based CoreDiff reconstructs visually plausible tooth structures, the tooth indicated by the green arrow exhibits a shape inconsistent with the GT, whereas I$^{2}$SB retains a discontinuous tooth contour. In comparison, TCGSB recovers a tooth shape and contour that closely match the GT while also preserving the fine pulp structure within the tooth. Moreover, although its explicit structural guidance targets the tooth region, the improvement is not confined to this region. At the extra-dental location indicated by the yellow arrow, TCGSB also achieves the most effective motion artifact removal among the compared methods while preserving local structures.

To further evaluate the anatomical quality of the corrected results, Case 2 visualizes the corresponding 3D tooth and pulp segmentation results. Despite the relatively modest differences in global PSNR and SSIM among the leading methods, TCGSB yields tooth and pulp morphologies that more closely agree with the GT. Several competing methods result in missing tooth regions or fragmented pulp branches, whereas TCGSB maintains more complete teeth and more continuous fine pulp structures.

\subsubsection{Performance on Real Motion Data}

\begin{figure}[t]
\centering
\includegraphics[width=0.9\columnwidth]{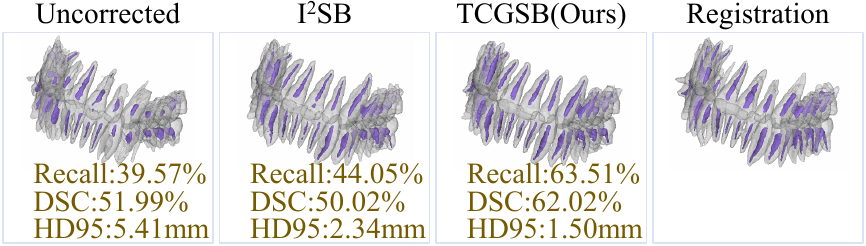}
\caption{Visualization of 3D tooth and pulp segmentations on real motion data (pulp metrics for the case shown).}
\label{fig4}
\end{figure}

Figure~\ref{fig3} presents a qualitative comparison on real motion data. Among all compared methods, TCGSB restores tooth structures that are most similar to those in the registered image. In the blue zoomed region, TCGSB produces clear tooth contours without merging adjacent teeth. Since real motion data are often accompanied by metal artifacts, we also present the restoration results for the metal-affected area in the red zoomed region. TCGSB effectively suppresses the metal artifacts while restoring a clear contour of the adjacent tooth, further demonstrating its stability on real motion data.

Figure~\ref{fig4} further presents the 3D tooth and pulp segmentation results. Among the uncorrected input, I$^{2}$SB, and TCGSB, TCGSB achieves the best performance on the pulp metrics. Across the 16 real-motion cases, TCGSB improves pulp recall/DSC over I$^{2}$SB from 35.64\%/43.57\% to 53.22\%/53.33\%.

Despite these gains, two limitations remain. Under severe motion where tooth structures are barely distinguishable, an inaccurate first-stage initialization can cause I$^{2}$SB to generate locally inconsistent or unsupported structures (red zoomed regions in Figure~\ref{fig2}). Moreover, sharing TIPs for both structural supervision and evaluation may introduce evaluation bias; independent validation with manual or clinical annotations remains needed.

\subsection{Ablation Studies}
\subsubsection{Component Analysis}

\begin{figure}[t]
\centering
\includegraphics[width=0.9\columnwidth]{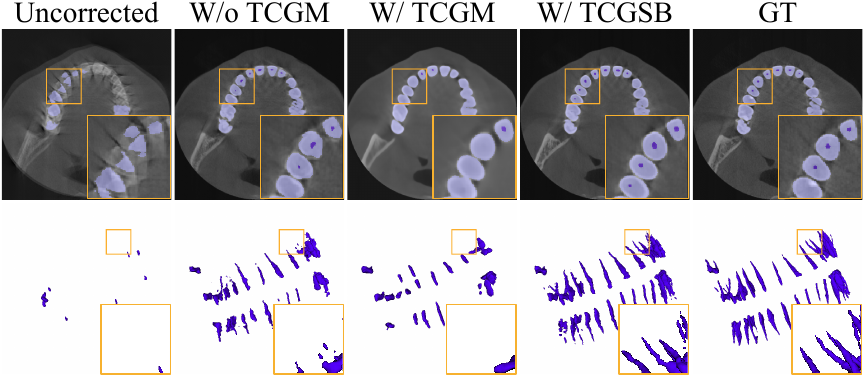} 
\caption{Visual ablation of TCGSB components on simulated motion data.}
\label{fig5}
\end{figure}

\begin{figure}[t]
\centering
\includegraphics[width=0.9\columnwidth]{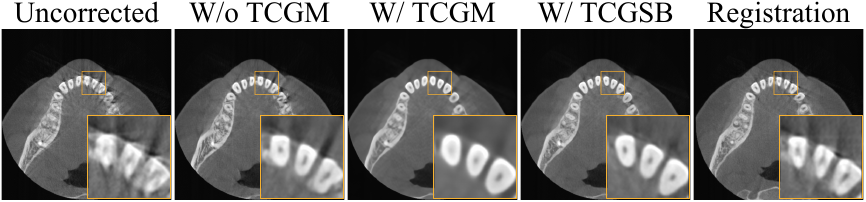}
\caption{Visual ablation of TCGSB components on real motion data.}
\label{fig6}
\end{figure}

Figure~\ref{fig5} qualitatively demonstrates the contributions of the two stages to anatomical recovery. Direct correction using I$^{2}$SB without TCGM partially restores the tooth appearance; however, the reconstructed pulp remains discontinuous. By leveraging tooth-region and boundary responses, TCGM produces cleaner and more regular tooth contours. Nevertheless, the pulp remains absent, indicating that deterministic endpoint construction primarily recovers coarse tooth anatomy. The complete TCGSB further improves the continuity of the tooth structures and yields a pulp segmentation whose morphology more closely matches the GT. Figure~\ref{fig6} shows a consistent trend in tooth-contour recovery on real motion data. These observations support the intended functions of the two stages: TCGM constructs a structurally more reliable degraded endpoint, whereas the subsequent I$^{2}$SB process refines anatomical details that remain unresolved after the first stage.

Tables~\ref{tab2_teeth} and~\ref{tab2_pulp} present the quantitative ablation results for tooth and pulp segmentation, respectively. Compared with the uncorrected results in Table~\ref{tab1}, Restormer improves all metrics, while TCGM further improves them, showing that tooth-region and boundary-guided residual modulation contributes beyond the preliminary restoration backbone. Using the TCGM output as the degraded endpoint for I$^{2}$SB yields the complete TCGSB. Compared with direct I$^{2}$SB in Table~\ref{tab1} and TCGM alone in Tables~\ref{tab2_teeth} and~\ref{tab2_pulp}, TCGSB achieves better performance across all tooth and pulp segmentation metrics. Although the PSNR and SSIM gains over TCGM are relatively small, the improved anatomical metrics and the recovered pulp details in the second row of Figure~\ref{fig5} indicate that bridge refinement mainly benefits fine-structure preservation rather than global pixel fidelity.

\subsubsection{Computational Efficiency}

Table~\ref{tab3} compares the computational costs of I$^{2}$SB, TCGM, and the complete TCGSB. As expected, TCGSB requires additional parameters and inference time because its two stages are executed sequentially. Nevertheless, its peak memory consumption remains manageable because the two models are executed independently rather than simultaneously, with the intermediate result passed from the first stage to the second. Moreover, TCGSB inference takes only 0.2 s per slice. Considering the substantial improvements in tooth and pulp preservation, this additional computational overhead represents a favorable trade-off between efficiency and anatomical fidelity.

\section{Conclusion}

We presented TCGSB, a two-stage image-domain framework for correcting motion artifacts in oral CBCT. TCGM uses tooth-region and boundary responses to modulate the restoration residual and construct a structure-guided degraded endpoint, which I$^{2}$SB subsequently refines. On simulated motion data, TCGSB achieved modest PSNR and SSIM gains while substantially outperforming all baselines on every tooth and pulp metric, and also showed strong anatomical gains on real data. These findings support our hypothesis that global pixel fidelity alone does not fully capture the preservation of fine dental anatomy. Nevertheless, TCGSB may produce local structural inconsistencies when severe motion leaves insufficient anatomical evidence for reliable endpoint construction. Future work will focus on improving correction robustness under severe motion.

\section*{Ethical Statement}
We obtained the clinical CBCT data from the Department of Stomatology at Peking University Third Hospital. The hospital's Medical Science Research Ethics Committee approved the protocol governing the use of these data in this study (project ID~M20251203, approval no.~966-02).

\section*{Acknowledgments}
This work was supported by the Beijing Natural Science Foundation (L2602113) and LargeV Instrument Corp., Ltd.

\bibliography{aaai2027}
\end{document}